\documentclass[letterpaper, 10 pt, conference]{ieeeconf}  

\IEEEoverridecommandlockouts                              

\usepackage{graphicx} 
\usepackage{times} 
\usepackage{amsmath} 
\usepackage{amssymb}  
\usepackage{subfiles}
\usepackage{array}
\usepackage{makecell}

\title{\LARGE \bf
DAS-Sim2Real: A Decoupled Actuator--Spring Sim2Real Framework for Reinforcement Learning with High-Reduction-Ratio, Low-Stiffness Series Elastic Actuators
}

\author{Manabu Endo$^{1}$, Yuta Koda$^{1}$, Norio Nagatsuka$^{1}$\\
\thanks{$^{1}$The authors are with Sony Interactive Entertainment,
        1-6-27 Konan, Minato-ku, Tokyo, 108-8270, Japan. 
        {\tt\small [Manabu.Endo, Yuta.Koda, Norio.Nagatsuka]@sony.com}}
}

\begin{document}

\maketitle
\thispagestyle{empty}
\pagestyle{empty}

\begin{abstract}
Reinforcement learning has significantly improved the locomotion capability of legged robots, but Sim2Real transfer remains challenging for robots equipped with low-stiffness series elastic actuators (SEAs), where large spring deformation causes substantial discrepancies between actuator- and joint-side motions. In this paper, we propose DAS-Sim2Real, a decoupled actuator--spring Sim2Real framework for low-stiffness SEAs that integrates high-gain actuator-space control, decoupled actuator--spring modeling, and corresponding policy action and observation design. In the decoupled representation, the closed-loop actuator dynamics are modeled as a second-order system with time delay, while the spring torque is computed from spring deflection using Hooke’s law. An applicability assessment across all three SEAs showed normalized RMS differences of 0.76--2.63\% between the actuator responses under the foot-contact and foot-suspended conditions, and a model identified from a single SEA was reused unchanged across all three identical SEA units. A policy trained entirely in simulation maintained continuous hopping throughout all three 5-s hardware trials on a 3-DoF single-legged robot, with mean flight times of 151, 153, and 156~ms. In contrast, an ideal-actuator ablation that neglected the identified closed-loop actuator dynamics failed to maintain continuous hopping throughout any of the three 5-s hardware trials. These results demonstrate zero-shot Sim2Real transfer with DAS-Sim2Real on the tested low-stiffness SEA platform.

\end{abstract}

\section{INTRODUCTION}

Recent advances in reinforcement learning (RL) have significantly improved the locomotion capability of legged robots, enabling highly agile and robust behaviors. One of the key factors behind this progress is simulation-based training. By learning RL policies in simulation, generalizable and high-performance policies can be trained efficiently. However, when a large Sim2Real gap exists between simulation and the real world, the performance of policies trained in simulation degrades significantly after deployment. Therefore, reducing the Sim2Real gap remains a fundamental challenge for RL-based legged locomotion.

Quasi-direct-drive (QDD) actuators have been widely adopted in dynamic legged robots such as the MIT Cheetah~\cite{wensing2017proprioceptive} and Mini Cheetah~\cite{katz2019mini}. Their low reduction ratio, low reflected inertia, and high backdrivability make joint-space control comparatively well behaved. In many RL-based locomotion systems, policies therefore output desired joint positions that are tracked by low-gain joint-space PD controllers~\cite{margolis2024rapid, xie2021dynamics}. This combination has proven effective for Sim2Real transfer, with low proportional gains providing torque-controller-like behavior and reducing sensitivity to modeling errors compared with stiff position tracking~\cite{xie2021dynamics}. However, because of their low reduction ratio, generating high output torque requires the motor itself to produce large torque. Since motor torque density is fundamentally limited by magnetic saturation, allowable current density, and magnetic material properties, it is difficult to substantially increase motor torque while maintaining a small actuator size. Consequently, combining a small motor with a high-reduction-ratio gearbox has become an attractive solution for realizing small, high-torque actuators.


\begin{figure}[t]
    \centering
    \includegraphics[
        width=\columnwidth,
        trim={52mm 8mm 47mm 1mm},
        clip
    ]{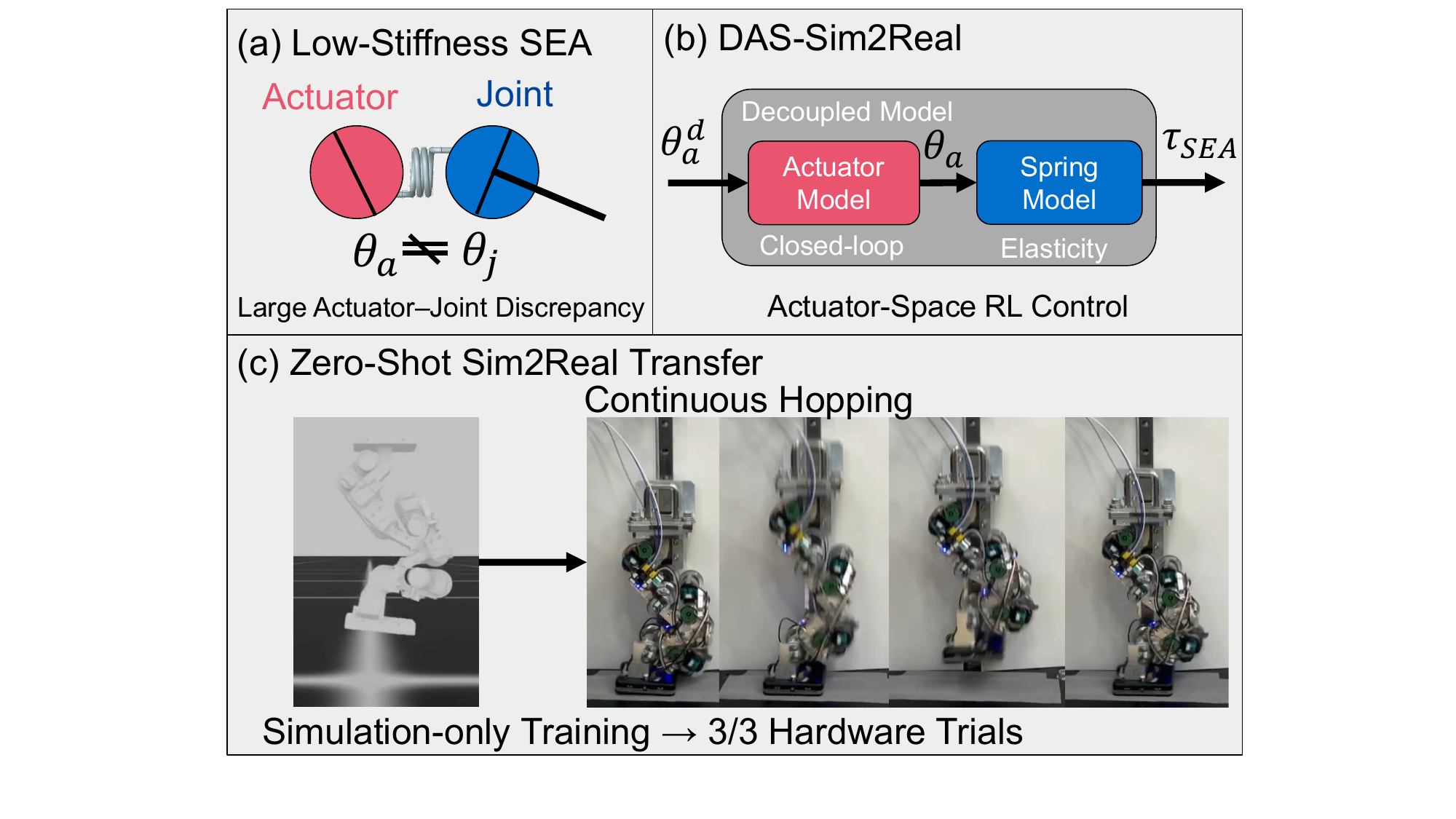}
    \caption{Overview of DAS-Sim2Real for low-stiffness SEAs. The framework separately represents the closed-loop actuator dynamics and spring elasticity and enables zero-shot Sim2Real transfer with continuous hopping.}
    \label{fig:teaser}
\end{figure}

However, a high-reduction-ratio actuator generally suffers from poor backdrivability and reduced impact tolerance. To mitigate these drawbacks, series elastic actuators (SEAs) place an elastic element in series between the actuator transmission and the load~\cite{pratt1995series}. The elastic element provides impact absorption, energy storage, and torque sensing through spring deflection, while enabling torque control through position control. Owing to these advantages, SEAs have been widely adopted in legged robots~\cite{radford2015valkyrie,  hutter2016anymal, koda2024development}. Nevertheless, from the perspective of Sim2Real transfer, the spring deformation must also be modeled, making accurate Real2Sim modeling considerably more challenging.

Existing Sim2Real studies on SEA-equipped legged robots have employed detailed physics-based actuator models, learned actuator models, or identified effective actuator dynamics ~\cite{gehring2016practice, hwangbo2019learning, rudin2022learning, bjelonic2026towards, scaldaferri2025otto}. However, their applicability in the low-stiffness regime considered in this work remains unclear. Large spring deformation in this regime causes substantial actuator--joint motion discrepancies, making it unclear whether conventional joint-space Real2Sim representations remain appropriate. For reference, the ANYdrive actuator was reported to have a spring stiffness of $180~\mathrm{N\,m/rad}$~\cite{jiang2018unified}, and the EM-Act used in the Otto quadruped~\cite{scaldaferri2025otto} employs a compliant element with a stiffness of $35~\mathrm{N\,m/rad}$~\cite{martignetti2024act}. In contrast, the SEA considered in this work has an identified spring stiffness of only $0.69~\mathrm{N\,m/rad}$ ($0.012~\mathrm{N\,m/deg}$)~\cite{koda2024development}.

Another line of research avoids the Sim2Real problem by training RL policies directly on real hardware~\cite{raffin2022learning, sambhus2023real}. However, real-world training increases mechanical wear and cannot exploit massively parallel simulation. These limitations motivate Real2Sim modeling methods specifically designed for low-stiffness SEAs.

In this paper, we propose DAS-Sim2Real, a Sim2Real framework for high-reduction-ratio, low-stiffness SEAs. To assess the applicability of the decoupled representation, we first examine whether the closed-loop actuator dynamics can be treated as approximately independent of joint-side loading. As illustrated in Fig.~\ref{fig:teaser}, the proposed framework then combines high-gain actuator-space control with decoupled actuator--spring modeling and corresponding policy action and observation design. This integrated framework enables simulation-only policy training and direct Sim2Real transfer to the target low-stiffness SEA platform.


The main contributions of this paper are summarized as follows:
\begin{enumerate}
\item We propose DAS-Sim2Real, a Sim2Real framework for high-reduction-ratio, low-stiffness SEAs that integrates high-gain actuator-space control, decoupled actuator--spring modeling, and corresponding policy action and observation design.
\item We experimentally assess the sensitivity of the closed-loop actuator dynamics to joint-side loading across all three SEAs on the target platform, thereby providing an applicability check for the decoupled representation.
\item We demonstrate reuse of a model identified from a single SEA across all three identical SEA units without actuator-specific re-identification.
\item We experimentally validate the role of the identified closed-loop actuator dynamics through a controlled ideal-actuator ablation and demonstrate direct Sim2Real transfer, with the policy trained with DAS-Sim2Real maintaining continuous hopping throughout all three 5-s hardware trials.
\end{enumerate}

\section{Related Work}

\subsection{SEAs for Legged Robots}

SEAs, originally proposed by Pratt and Williamson~\cite{pratt1995series}, introduce an elastic element in series between the actuator transmission and the load. SEA-equipped legged robots have been developed across diverse morphologies, including humanoids~\cite{radford2015valkyrie}, quadrupeds~\cite{hutter2016anymal}, and single-legged robots~\cite{koda2024development}. However, the series elasticity introduces additional dynamics that must be represented accurately when transferring simulation-trained controllers to real robots.


\subsection{SEA Modeling and Sim2Real Transfer}

Accurate modeling of SEA dynamics has long been recognized as important for transferring simulation-optimized controllers to real robots. Gehring et al.~\cite{gehring2016practice} developed and validated an accurate model of the compliant actuation system to improve agreement between simulated and real quadruped motions. Park et al.~\cite{park2016dynamic} further showed that neglecting load-side dynamics can lead to inaccurate SEA models under varying load conditions and proposed an unlumped two-mass representation validated through system identification.

Raffin et al.~\cite{raffin2024open} reported that a simulation-trained RL policy failed to transfer to an elastic quadruped under a training setup without domain randomization or task-specific techniques.
To reduce the Sim2Real gap while retaining simulation-based policy training, actuator networks~\cite{hwangbo2019learning, rudin2022learning} learn actuator dynamics from measured data, PACE~\cite{bjelonic2026towards} identifies actuator parameters from real-robot experiments before policy training, and Scaldaferri et al.~\cite{scaldaferri2025otto} identified effective low-level actuator parameters for an SEA-driven quadruped. For high-gear-ratio humanoids, Singh et al.~\cite{singh2023learning} incorporated motor-current feedback into humanoid locomotion policies to mitigate actuator-level torque-tracking discrepancies. 
More recently, Yamamori et al.~\cite{yamamori2026actuator} proposed actuator reality shaping, which shapes the physical closed-loop actuator response to match a prescribed second-order reference model used in simulation, and demonstrated zero-shot transfer across high-gear-ratio robot platforms.

However, it remains unclear how to construct a Sim2Real framework that explicitly accounts for the large actuator--joint motion discrepancies arising in low-stiffness SEAs. This work addresses this gap by first assessing the load sensitivity of the closed-loop actuator dynamics and then integrating a decoupled actuator--spring representation with actuator-space control and corresponding RL action and observation design.

\section{Method}

\begin{figure}[t]
    \centering
    \includegraphics[
        width=\columnwidth,
        trim={40mm 20mm 45mm 25mm},
        clip
    ]{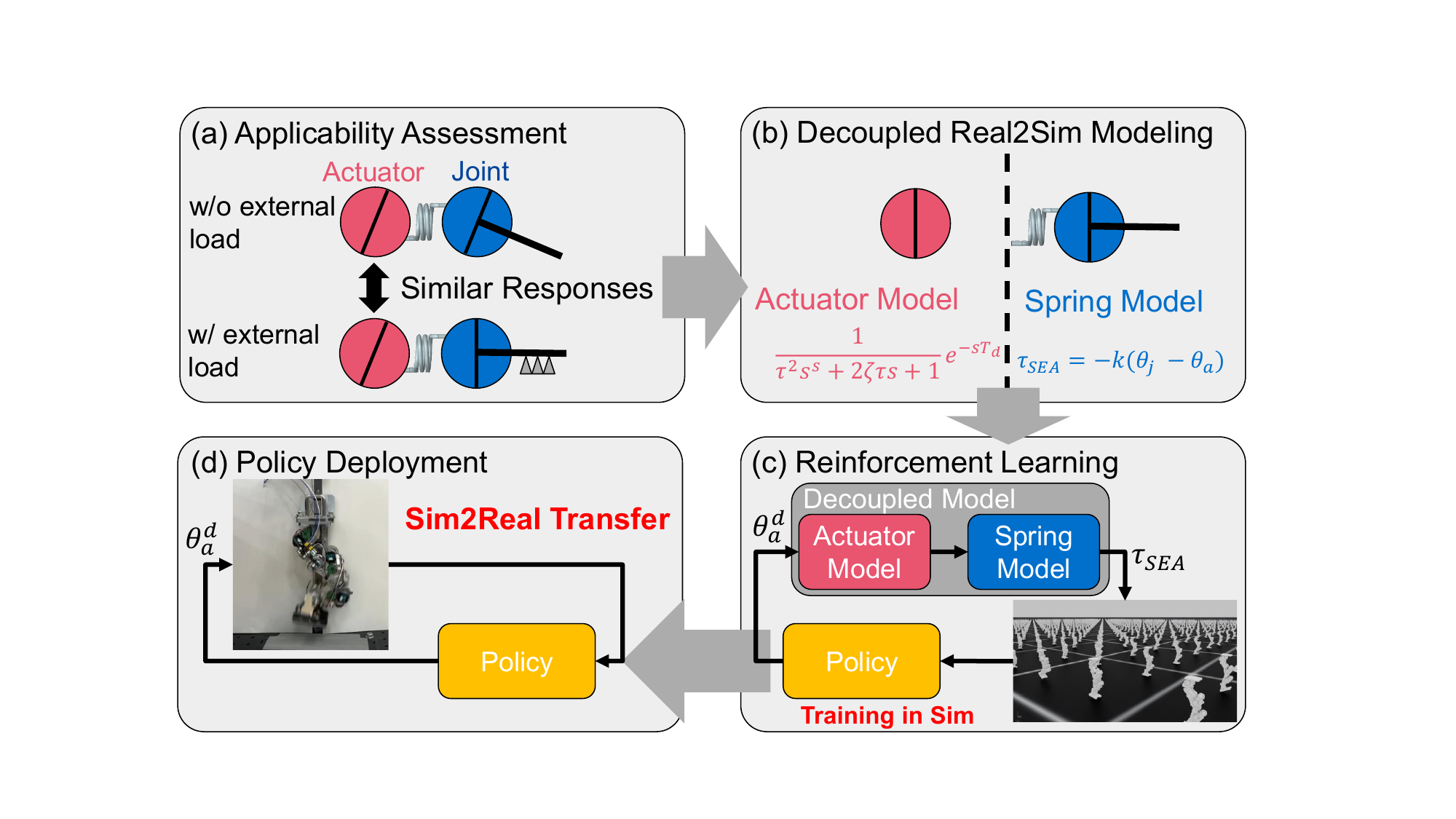}
    \caption{Overview of DAS-Sim2Real.}
    \label{framework}
\end{figure}

\subsection{Overview}
The overall framework is illustrated in Fig.~\ref{framework}. After assessing the load sensitivity of the closed-loop actuator dynamics, the actuator and spring are modeled separately, and an RL policy is trained in simulation and deployed to the real robot.


\subsection{Applicability of the Proposed Method}

\textbf{Target System:}
The target platform is a small 3-DoF single-legged robot equipped with proprietary high-reduction-ratio SEAs. In the present experiments, the SEAs were operated at 12~V, rather than the 15~V used in~\cite{koda2024development}, to reduce the risk of mechanical damage to the platform. The SEA design has a gear ratio of 1:61.4, a reported stall torque of 1.33~N\,m, and a backlash of 0.22$^\circ$~\cite{koda2024development}.

\textbf{Low-Level Actuator Control:}
\label{sec:low_level_actuator_control}
Each SEA is controlled in actuator coordinates by a high-gain PD
position controller. For actuator \(i\), the actuator torque command
is given by
\begin{equation}
    \tau_{a,i}^{\mathrm{cmd}}
    =
    K_p e_{a,i}
    +
    K_d \dot{e}_{a,i}
    +
    \hat{\tau}_{\mathrm{SEA},i},
    \qquad
    e_{a,i}
    =
    \theta_{a,i}^{d}
    -
    \theta_{a,i},
    \label{eq:low_level_actuator_control}
\end{equation}
where \(\hat{\tau}_{\mathrm{SEA},i}\) is the spring-torque
feedforward term estimated from the measured spring deflection.

\begin{figure}[t]
    \includegraphics[
        width=\columnwidth,
        trim={10mm 80mm 10mm 45mm},
        clip
    ]{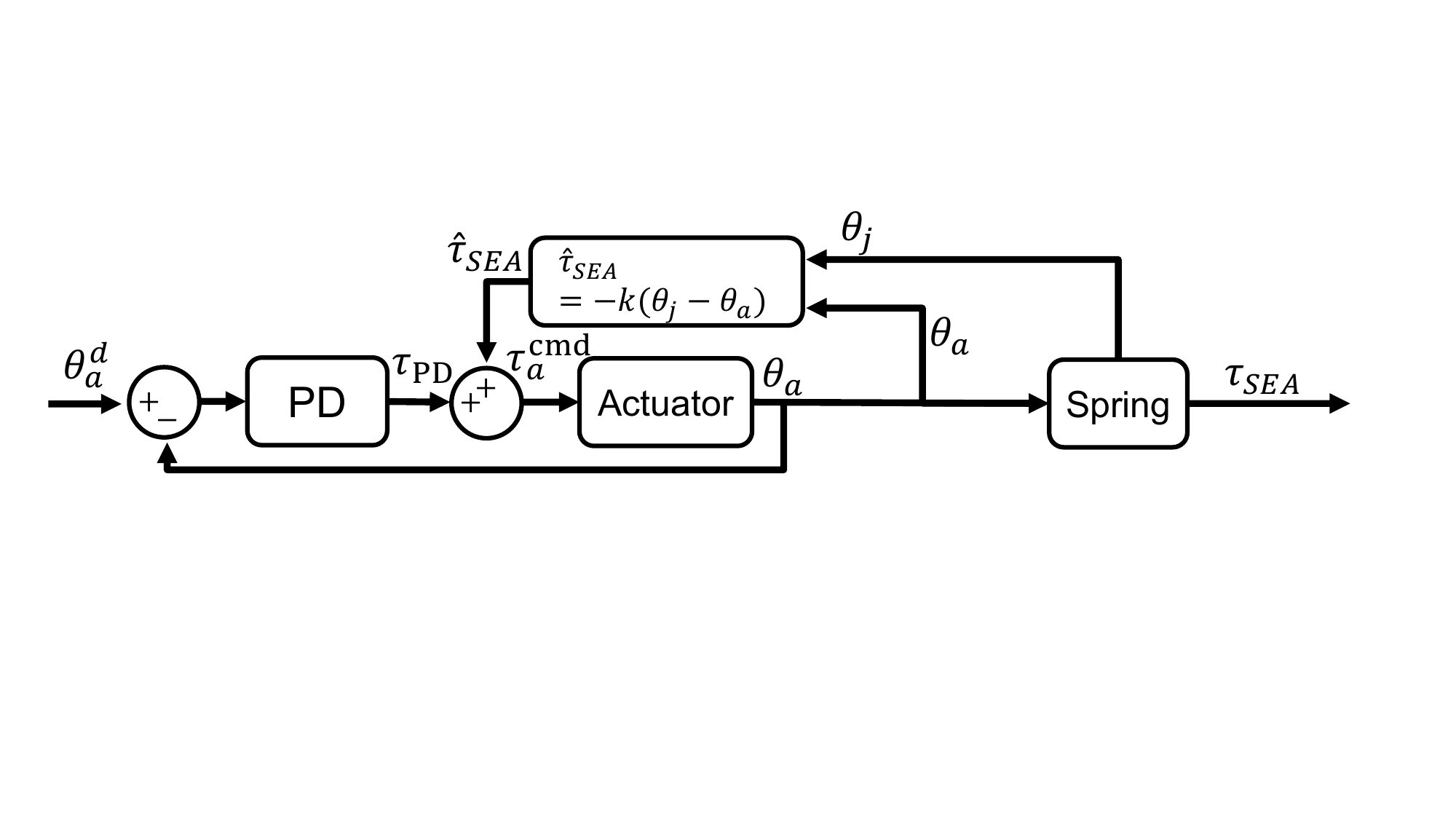}
    \caption{Block diagram of the SEA with high-gain PD position control and spring-torque feedforward compensation.}
    \label{actuator_control}
\end{figure}

The firmware-level proportional and derivative gain values were set to
\(k_p=30\) and \(k_d=80\), respectively. Using the lumped
actuator-output torque conversion factor \(K_{\mathrm{act}}=0.236\),
which accounts for the gear ratio, motor torque constant, and
current-command scaling, the corresponding effective gains are
\begin{equation}
\begin{aligned}
    K_p &= K_{\mathrm{act}} k_p
         = 7.08~\mathrm{N\,m/rad}, \\
    K_d &= K_{\mathrm{act}} k_d
         = 18.9~\mathrm{N\,m\,s/rad}.
\end{aligned}
\label{eq:effective_pd_gains}
\end{equation}
The same gains were used for all three actuators. These gains were selected to provide tight actuator-side position tracking despite the low-stiffness series elasticity. The same controller parameters were used in the applicability test, actuator identification, and policy deployment. The control architecture is illustrated in Fig.~\ref{actuator_control}.

\textbf{Applicability Assessment:}
The key approximation underlying the proposed decoupled model is that the closed-loop actuator dynamics are approximately independent of joint-side loading. We assess this approximation by comparing actuator-angle step responses under two joint-side loading conditions.

The actuator-angle step response is first measured under the foot-suspended condition and then under the foot-contact condition. This assessment is intended as a practical diagnostic rather than a universal binary criterion. The discrepancy is quantified by the RMS difference between the two actuator-angle responses and is also normalized by the step amplitude. When the discrepancy between the two responses is small relative to the actuator motion relevant to the target task, the closed-loop actuator dynamics are treated as approximately load-independent and the proposed decoupled model is adopted. Otherwise, a coupled modeling approach should be considered.

\subsection{Decoupled Real2Sim Modeling}

\textbf{Actuator Model and Identification:}
The closed-loop actuator dynamics are modeled as a second-order system with a time delay. The input to the actuator model is the desired actuator angle $\theta_a^d$, and the output is the actual actuator angle $\theta_a$. The transfer function is defined as
\begin{equation}
    G_a(s)
    =
    \frac{\Theta_a(s)}
         {\Theta_a^d(s)}
    =
    \frac{1}
         {\tau^2s^2 + 2\zeta\tau s + 1}
    e^{-T_d s},
    \label{eq:actuator_model}
\end{equation}
where $\tau$ is the inverse natural frequency, $\zeta$ is the damping ratio, and $T_d$ is the time delay.

The model parameters $\tau$, $\zeta$, and $T_d$ are identified from the measured actuator angle response to a step command by minimizing the following objective function:

\begin{equation}
    \boldsymbol{p}^{*}
    =
    \arg\min_{\boldsymbol{p}}
    \sum_{i=1}^{N}
    \left(
        \theta_{a,i}^{\mathrm{meas}}
        -
        \theta_{a,i}^{\mathrm{model}}(\boldsymbol{p})
    \right)^2,
    \label{eq:actuator_identification}
\end{equation}
where
$\boldsymbol{p}=[\tau,\zeta,T_d]^{\mathrm T}$.

The constraints are given by $\zeta \geq 0.05$, $\tau \in [\tau_{\min},2.0]$~s, and $T_d \in [0,0.2]$~s, where $\tau_{\min}=\max(0.01,2\Delta t)$. The time delay $T_d$ is discretized in increments of the sampling interval $\Delta t$. For each candidate value of $T_d$, $\tau$ and $\zeta$ are optimized using L-BFGS-B, and the parameter set yielding the minimum objective is selected.

\textbf{Spring Model:}
The spring torque is modeled using Hooke's law as
\begin{equation}
    \tau_{SEA} = -k \left(\theta_j - \theta_a\right),
    \label{eq:spring_torque}
\end{equation}
where $\tau_{SEA}$ is the spring torque, $k$ is the spring stiffness, $\theta_j$ is the joint angle, and $\theta_a$ is the actuator angle. The spring stiffness was previously identified as $k=0.69~\mathrm{N\,m/rad}$   ($0.012~\mathrm{N\,m/deg}$)~\cite{koda2024development}, and this value is used throughout this work.

\textbf{Simulation Implementation:}
The identified actuator model is implemented as a discrete-time second-order system in Isaac Lab~\cite{mittal2025isaac} and evaluated at every simulation step. The identified time delay is reproduced using a FIFO buffer. The resulting actuator angle is used to compute the spring torque according to~\eqref{eq:spring_torque}, which is then applied to the robot dynamics. The physics simulation is executed at 500~Hz, whereas the policy is evaluated at 250~Hz.

\subsection{Reinforcement Learning}

The policy is trained entirely in simulation using DAS-Sim2Real, allowing simulation-only states for the privileged critic and reward computation.

\textbf{Policy Optimization:}
The policy was optimized using PPO~\cite{schulman2017proximal} with an asymmetric actor-critic architecture~\cite{Pinto-RSS-18}. Training used 65,536 environments for 2,000 iterations, 64-step rollouts, and a learning rate of $1\times10^{-4}$. The actor and critic used MLPs with hidden-layer sizes $(256,256,256)$ and $(512,256,256)$, respectively. For each training configuration, a single training run was performed using one random seed. All policy-training experiments were performed on an NVIDIA RTX 4090.

\textbf{Observation:}
The actor uses only observations available on the real robot, while the critic additionally uses the privileged contact state. Gaussian observation noise is applied during training with standard deviations of 0.01~rad for angles, 0.5~rad/s for angular velocities, 0.01~N\,m for estimated joint torques, 1.0~m/s$^2$ for foot linear acceleration, and 1.0~rad/s for foot angular velocity.

Separate actuator- and joint-side encoders provide both actuator and joint states, consistent with their explicit representation in the proposed Real2Sim model. Singh et al.~\cite{singh2023learning} demonstrated that motor-current-derived actuator-torque feedback can mitigate torque-tracking discrepancies in a high-gear-ratio humanoid. In our low-stiffness SEA setting, we instead use joint torque estimated from spring deflection via Hooke’s law~\cite{koda2024development} as an observation.

A foot-mounted IMU provides the $y$-axis angular velocity and the $x$- and $z$-axis linear accelerations relevant to sagittal-plane motion~\cite{katayama2025learning}, where the $x$-, $y$-, and $z$-axes correspond to the forward, lateral, and upward directions, respectively.

The actor and critic receive a five-step observation history
$\mathbf{o}^{\mathrm{hist}}_t = \{\mathbf{o}_{t-4},\ldots,\mathbf{o}_t\}$, excluding the privileged contact state. A two-step delay is applied to the joint states, estimated joint torques, and foot IMU measurements to account for sensing latency, whereas no additional delay is applied to the actuator states because the command-to-actuator-state delay is already captured by the identified closed-loop actuator model.

The actor and critic observation spaces for a single step are summarized in Table~\ref{obs_space}.

\begin{table}[t]
\caption{Actor and critic observations for a single time step. During training, five consecutive observation steps are stacked for all inputs except the contact state.}
\label{obs_space}
\centering
\begin{tabular}{lccc}
\hline
Input & Actor & Critic & Dimension \\
\hline
Joint angles & \checkmark & \checkmark & 3 \\
Joint velocities  & \checkmark & \checkmark & 3 \\
Actuator angles & \checkmark & \checkmark & 3 \\
Actuator velocities  & \checkmark & \checkmark & 3 \\
Estimated joint torques  & \checkmark & \checkmark & 3 \\
Foot IMU x,z accelerations~\cite{katayama2025learning} & \checkmark & \checkmark & 2\\
Foot IMU y angular velocity~\cite{katayama2025learning} & \checkmark & \checkmark & 1 \\
Last actions & \checkmark & \checkmark & 3 \\
Contact state &   & \checkmark & 1 \\
\hline
\end{tabular}
\end{table}

\textbf{Action:}
The policy action $\boldsymbol{a}(t)$ specifies the desired actuator angles. The commands are smoothed using a first-order low-pass filter before being sent to the low-level actuator controller:
\begin{equation}
\boldsymbol{\theta}_{a}^{d}(t)
=
0.8
\boldsymbol{\theta}_{a}^{d}(t-1)
+
0.2
\boldsymbol{a}(t),
\end{equation}

\textbf{Reward:}
The reward function is designed to encourage stable and high vertical hopping while suppressing undesirable behaviors. It consists of reward terms for torso height, torso velocity, foot horizontal position stabilization, foot inclination, desired actuator angle rate, desired actuator angle smooth, and early termination. The complete reward function is summarized in Table~\ref{reward_terms}. In the foot inclination term, $\boldsymbol{g}_{\mathrm{foot},xy}$ denotes the horizontal components of the gravity vector expressed in the foot frame.

\begin{table}[t]
\caption{Reward Terms}
\label{reward_terms}
\centering
\small
\setlength{\tabcolsep}{3pt}
\renewcommand{\arraystretch}{1.25}
\begin{tabular}{
    >{\raggedright\arraybackslash}m{0.28\columnwidth}
    >{\centering\arraybackslash}m{0.45\columnwidth}
    >{\centering\arraybackslash}m{0.2\columnwidth}
}
\hline
Reward term & Expression & Weight \\
\hline
Torso height
& $\max\left(z_{\mathrm{torso}}-0.005,\,0\right)$
& 250.0 \\
Torso velocity
& $\max\left(\dot{z}_{\mathrm{torso}},\,0\right)$
& 100.0 \\
Foot horizontal position stabilization
& $\exp\left(-3000\left(x_{\mathrm{foot}}-x_{\mathrm{foot}}^{\mathrm{init}}\right)^2\right)$
& 20.0 \\
Foot inclination
& $\exp\left(-5.0
\left\|\boldsymbol{g}_{\mathrm{foot},xy}\right\|^2\right)$
& 5.0 \\
Desired actuator angle rate
& $\|\theta_a^d(t)-\theta_a^d(t-1)\|^2$
& -5.0 \\
Desired actuator angle smooth
& {\footnotesize $\|\theta_a^d(t)-2\theta_a^d(t-1)+\theta_a^d(t-2)\|^2$}
& -5.0 \\
Termination
& $\mathbf{1}_{\mathrm{termination}}$
& -1000.0 \\
\hline
\end{tabular}
\end{table}

\textbf{Domain Randomization:}
During training, the static and dynamic friction coefficients and restitution coefficient were uniformly randomized over $[0.1,1.0]$, $[0.0,0.9]$, and $[0.0,0.1]$, respectively. The link-mass and SEA spring-stiffness scales were uniformly randomized over $[0.9,1.1]$ and $[0.7,1.3]$, while the joint-friction scale was sampled log-uniformly over $[0.4,2.5]$. CoM and initial joint-position offsets were uniformly randomized over $[-0.01,0.01]$~m and $[-0.1,0.1]$~rad, respectively.

\subsection{Policy Deployment}
The trained policy was exported to ONNX and executed on the real robot using ONNX Runtime. The deployment pipeline used the same observation history, delay handling, and action filtering as in training.


\section{Experiments}

This section evaluates the applicability of the decoupled representation and the identified actuator model, Sim2Real hopping performance, a controlled ideal-actuator ablation, and representative joint-space Real2Sim configurations on the target platform.

\subsection{Applicability Assessment and Actuator Model Identification}

\textbf{Experimental Conditions:}
The applicability assessment was conducted on all three SEAs of the 3-DoF single-legged robot. A step command from $0^\circ$ to $30^\circ$ was applied to the desired actuator angle, and the actuator angle was recorded at a sampling interval of 2~ms (500~Hz). The low-level actuator controller shown in Fig.~\ref{actuator_control} was used under both test conditions.

Two foot-ground conditions were considered: the foot-suspended condition with the foot above the ground and the foot-contact condition with the foot on the ground. One step response was recorded under each condition for each SEA.

\begin{figure}[t]
    \includegraphics[
        width=\columnwidth,
    ]{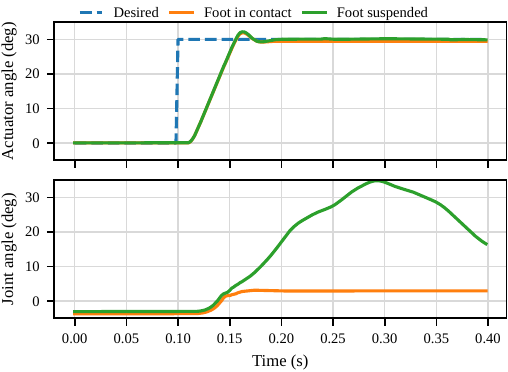}
    \caption{Representative hip SEA responses to a $0^\circ$--$30^\circ$ actuator-angle step command under two joint-side conditions. The upper panel shows the desired and measured actuator angles under the foot-contact and foot-suspended conditions, while the lower panel shows the corresponding joint angles. Although the joint responses differed substantially, the actuator responses remained similar.}
    \label{fig:applicability_result}
\end{figure}

\textbf{Applicability Assessment:}
Figure~\ref{fig:applicability_result} shows representative hip SEA responses under the foot-suspended and foot-contact conditions. Despite substantially different joint motions, the actuator responses remained similar.

The RMS differences between the actuator responses under the two conditions, computed over the post-step interval from 0.1 to 0.4~s, were $0.54^\circ$, $0.23^\circ$, and $0.79^\circ$ for the hip, knee, and ankle, respectively, corresponding to 1.81\%, 0.76\%, and 2.63\% of the $30^\circ$ step amplitude. The consistently small discrepancies across all three SEAs support treating the closed-loop actuator dynamics as approximately independent of the joint-side load under the tested conditions.

\textbf{Actuator Model Identification and Parameter Sharing:}
The actuator model parameters were identified using only the hip actuator step response measured with the foot suspended above the ground, using the constrained L-BFGS-B optimization described in~\eqref{eq:actuator_identification}. The identified parameters were $\tau=16$~ms, $\zeta=0.79$, and $T_d=10$~ms.

\begin{figure}[t]
    \centering
    \includegraphics[
        width=\columnwidth,
    ]{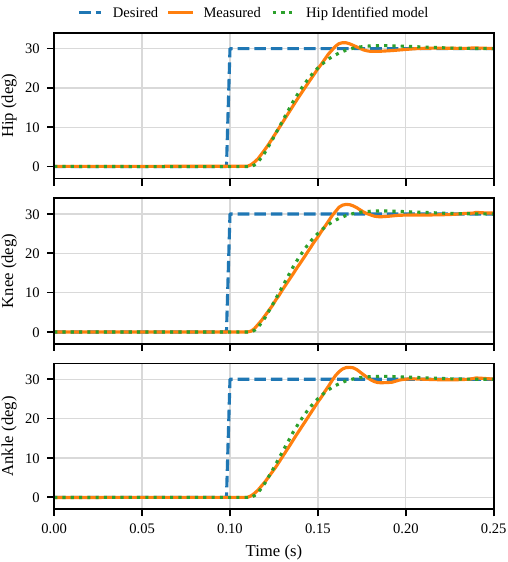}
    \caption{Actuator-model fit and cross-actuator evaluation across the three SEAs. The model parameters were identified using only the hip actuator and applied unchanged to the knee and ankle actuators. The RMSEs over the post-step interval from 0.1 to 0.25~s were $0.89^\circ$, $1.13^\circ$, and $1.29^\circ$ for the hip,     knee, and ankle, respectively.}
    \label{fig:actuator_identification}
\end{figure}

Figure~\ref{fig:actuator_identification} compares the measured actuator responses of the hip, knee, and ankle with the responses predicted using the same parameter set identified from the hip. No re-identification was performed for the knee or ankle. The RMSEs, computed over the post-step interval from 0.1 to 0.25~s, were $0.89^\circ$, $1.13^\circ$, and $1.29^\circ$ for the hip, knee, and ankle, respectively. These results demonstrate that the identified closed-loop actuator model could be reused across all three identical SEA units of the target platform without actuator-specific re-identification. The same parameter set was therefore used for all three actuator models during policy training.

\subsection{Real Robot Hopping Evaluation}

\textbf{Experimental Conditions:}
The robot was mounted on the linear-slider test fixture described in~\cite{koda2024development}, which constrained all base motion except vertical translation. The same mechanical setup and contact surface were used throughout the hardware experiments.

Flight time was used as the performance metric. The normal contact force \(F_{\mathrm{foot}}\) was measured using the force sensor on the foot. Takeoff was defined as the instant at which \(F_{\mathrm{foot}}\) fell below the contact threshold \(F_{\mathrm{th}}=10~\mathrm{N}\), and touchdown was defined as the subsequent instant at which it exceeded the same threshold.

A hardware trial was considered successful when repeated takeoff–touchdown cycles were maintained throughout the 5-s evaluation interval.

\textbf{Sim2Real Hopping:}
The policy trained entirely in simulation using DAS-Sim2Real was deployed directly to the real robot without real-world fine-tuning or actuator-specific re-identification.

\begin{figure}[t]
    \centering
    \includegraphics[width=\columnwidth]
    {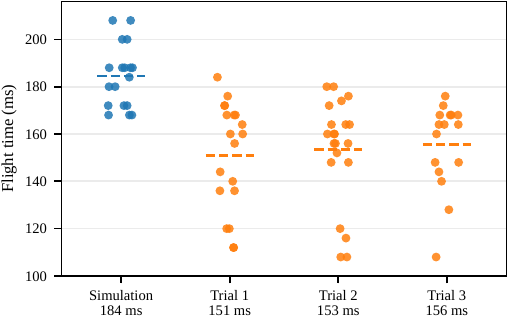}
    \caption{Comparison of simulated and real-robot flight times across three hardware trials. Dots indicate individual flight times and dashed horizontal lines their means: 184~ms in simulation and 151, 153, and 156~ms in hardware trials 1--3, respectively.}
    \label{fig:flight_time_comparison}
\end{figure}

The same trained policy was evaluated in three hardware trials and maintained continuous vertical hopping throughout all three 5-s trials. As shown in Fig.~\ref{fig:flight_time_comparison}, the mean flight time was 184~ms in simulation and 151, 153, and 156~ms in the three hardware trials, respectively.

\textbf{Actuator-Model Ablation:}
To evaluate the effect of modeling the closed-loop actuator dynamics, we trained an additional policy using an ideal actuator model, \(\theta_a=\theta_a^d\), thereby neglecting the identified second-order dynamics and time delay, while keeping the remaining training and control configuration unchanged.

\begin{figure}[t]
    \centering
    \includegraphics[
        width=\columnwidth,
        trim={70mm 25mm 70mm 25mm},
        clip
    ]{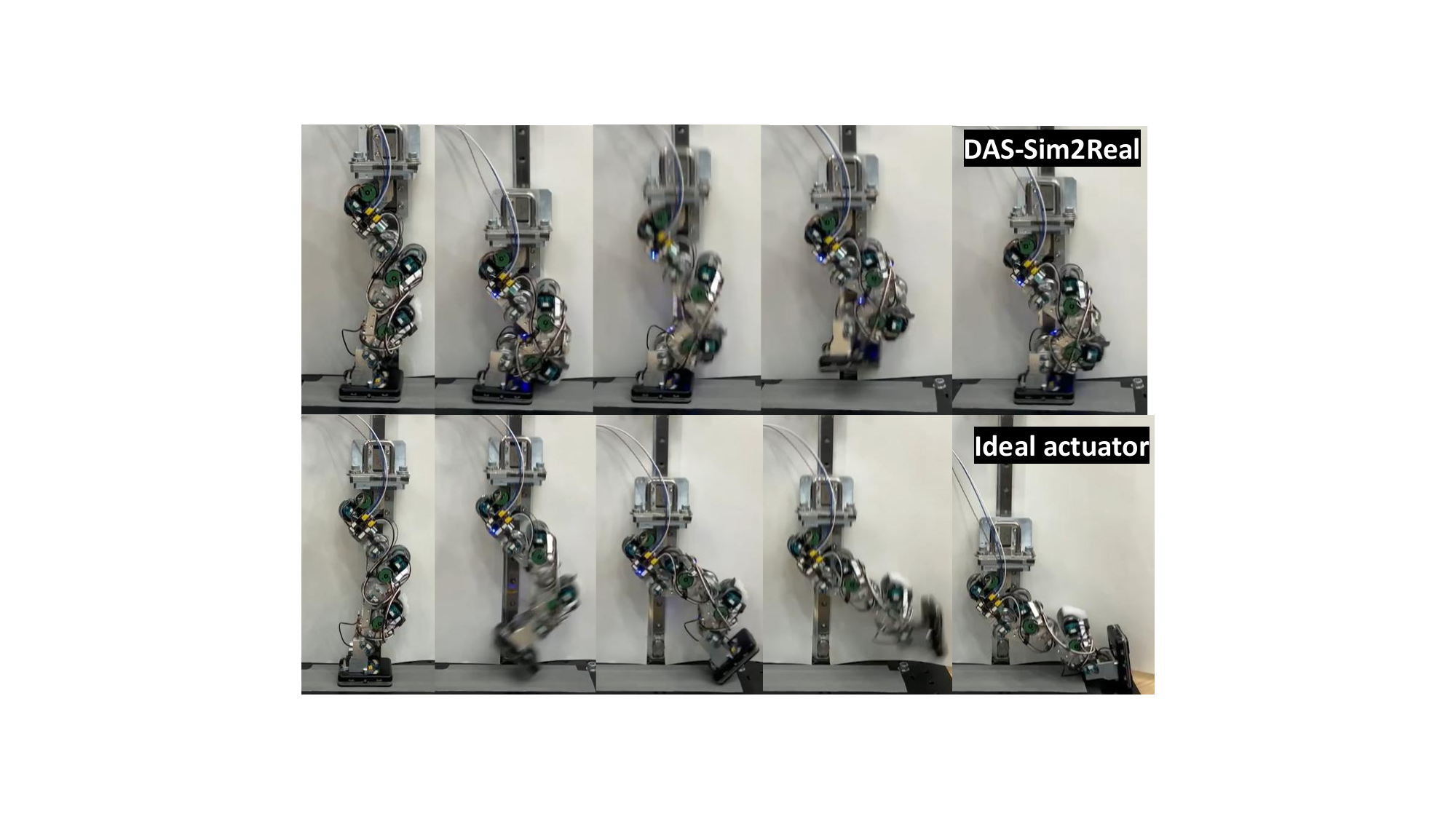}
    \caption{Representative hardware sequences for the controlled actuator-model ablation. The policy trained with DAS-Sim2Real maintained continuous hopping throughout all three 5-s trials (3/3), whereas the ideal-actuator policy failed to maintain continuous hopping in any of the three 5-s trials (0/3). The actuator model was the only intentionally modified component of the training configuration.}
    \label{fig:actuator_model_ablation}
\end{figure}

Although the ideal-actuator policy achieved continuous hopping in simulation, it failed to maintain continuous hopping in any of the three 5-s hardware trials. In contrast, the policy trained with DAS-Sim2Real maintained continuous hopping throughout all three trials. Representative hardware behaviors of the DAS-Sim2Real and ideal-actuator policies are shown in Fig.~\ref{fig:actuator_model_ablation}.

\subsection{Diagnostic Evaluation of Joint-Space Real2Sim Configurations on the Target Platform}

\textbf{Evaluation Protocol:}
To contextualize DAS-Sim2Real on the target platform, we additionally evaluated representative joint-space Real2Sim configurations based on PACE~\cite{bjelonic2026towards} and an LSTM actuator network~\cite{rudin2022learning}. Because these configurations differed from the proposed framework in feedback coordinates, gains, policy actions, and actuator-related observations, the following experiments are configuration-level evaluations rather than controlled comparisons of actuator models.

The proposed framework used desired actuator-angle commands tracked by the high-gain actuator-space PD controller, whereas PACE and the LSTM actuator network used desired joint-angle commands tracked by a low-gain joint-space PD controller. Spring-torque feedforward compensation described in Section~\ref{sec:low_level_actuator_control} was enabled in both control configurations, with the feedforward sign adjusted consistently with the actuator- or joint-space torque convention.

For the proposed framework, the effective actuator-output-torque gains were set as in~\eqref{eq:effective_pd_gains}. For PACE and the LSTM actuator-network configuration, which were controlled in joint coordinates, the firmware gains were reduced to $k_p^{\mathrm{joint}}=0.1$ and $k_d^{\mathrm{joint}}=1.0$, corresponding to effective joint-output-torque gains of $K_p^{\mathrm{joint}}=K_{\mathrm{act}} k_p^{\mathrm{joint}}=0.0236~\mathrm{N\,m/rad}$ and $K_d^{\mathrm{joint}}=K_{\mathrm{act}} k_d^{\mathrm{joint}}=0.236~\mathrm{N\,m\,s/rad}$, respectively. These reduced gains were required to suppress the large oscillations observed when the low-stiffness SEA was controlled in joint coordinates.

For the proposed framework, the policy action was the desired actuator angle, whereas the joint-space configurations were defined in terms of desired joint angles. Because actuator-side states were not explicitly represented in the joint-space simulation models, actuator angle and actuator velocity were excluded from the corresponding policy observations. All other observation components were kept unchanged. For the LSTM actuator-network configuration, the action-rate and action-smoothness reward terms were computed from desired joint angles instead of desired actuator angles.

\textbf{PACE-Based Configuration:}
PACE~\cite{bjelonic2026towards} identifies simulation parameters by minimizing discrepancies between measured and simulated robot trajectories. Following its fixed-base trajectory-matching formulation, we applied trajectory-based parameter identification to the target platform using the fixed-base joint reference trajectory and the low-gain joint-space PD controller described above.

\begin{figure}[t]
    \centering
    \includegraphics[
        width=\columnwidth,
    ]{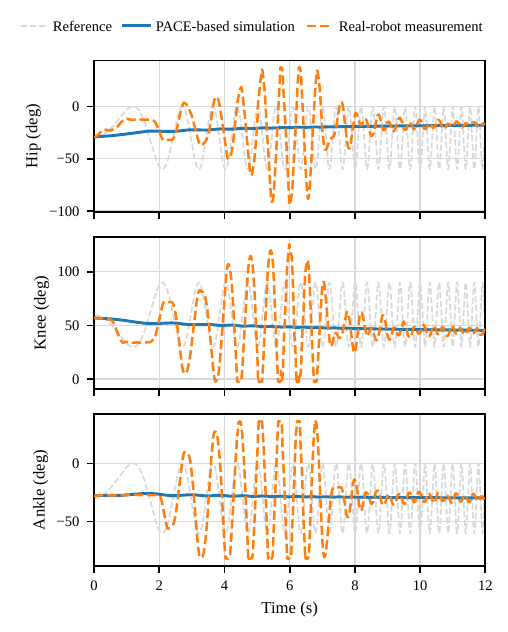}
    \caption{
    Comparison of the reference, PACE-based simulation,
    and real-robot joint trajectories. The PACE-based simulation did not reproduce the large oscillatory responses
    observed in the real-robot measurements, particularly during
    the transient phase.
    }
    \label{fig:pace_identification_failure}
\end{figure}

As shown in Fig.~\ref{fig:pace_identification_failure}, the real-robot joint responses exhibited large spring-induced oscillations despite the reduced feedback gains. The PACE-based simulation did not reproduce the amplitudes or transient behavior of these oscillations, and substantial trajectory discrepancies remained for all three joints. We therefore did not proceed to policy training or real-robot deployment for this configuration.

\textbf{LSTM Actuator-Network Configuration:}
We implemented a learning-based joint-space Real2Sim configuration using LSTM actuator networks following Rudin et al.~\cite{rudin2022learning}. Separate single-layer LSTMs with 128 hidden units were trained for the three joints using the same 4-min real-robot recording sampled at 500~Hz with 64-step sequences. For each joint, the network received the current joint-position error $\theta_{j,i}^{d}-\theta_{j,i}$ and joint velocity $\dot{\theta}_{j,i}$ as a two-dimensional input and predicted the joint torque. Temporal actuator dynamics were captured by the recurrent state of the LSTM. Both the simulated actuator-network model and the real-robot controller used the same desired joint-angle interface corresponding to the low-gain joint-space control configuration described above.

\begin{figure}[t]
    \centering
    \includegraphics[
        width=\columnwidth,
    ]{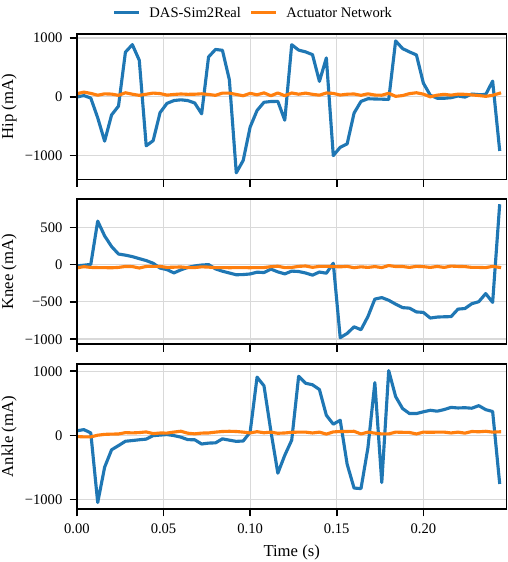}
    \caption{Motor-current trajectories under DAS-Sim2Real and the LSTM actuator-network configuration during the initial 244-ms deployment interval. The interval corresponds to the time from policy activation to the first takeoff under DAS-Sim2Real and was applied identically to both configurations.
    }
    \label{fig:proposed_actuator_net_comparison}
\end{figure}

The policy trained using the LSTM actuator network achieved continuous hopping in simulation, but failed to achieve takeoff after direct deployment to the real robot. Motor currents were compared with those of the proposed framework over the same 244-ms interval from policy activation, corresponding to the time preceding the first takeoff under DAS-Sim2Real. The RMS currents under DAS-Sim2Real were 542, 427, and 461~mA for the hip, knee, and ankle, respectively, whereas those of the configuration using the LSTM actuator network were 45, 33, and 45~mA. The actuator-network configuration produced substantially lower motor currents on hardware than the proposed framework, as shown in Fig.~\ref{fig:proposed_actuator_net_comparison}.

\subsection{Discussion and Limitations}

The ideal-actuator ablation provides the most direct evidence for the role of the identified closed-loop actuator dynamics in Sim2Real transfer. Both actuator-model conditions achieved continuous hopping in simulation, whereas the DAS-Sim2Real configuration succeeded in all three hardware trials and the ideal-actuator configuration failed in all three trials. Because the actuator model was the only intentionally modified component, this result supports the importance of representing the identified closed-loop actuator dynamics on the tested platform. The remaining flight-time gap between simulation (184~ms) and hardware (151--156~ms) indicates that residual Sim2Real discrepancies remain.

Across the three SEAs, the normalized RMS differences between the foot-contact and foot-suspended actuator responses ranged from 0.76\% to 2.63\%, supporting the decoupled approximation under the tested conditions. The hip-identified model also reproduced the knee and ankle responses without re-identification, supporting parameter sharing across the identical SEA units.

The PACE and LSTM actuator-network results compare complete Real2Sim/control configurations rather than isolated actuator models because feedback coordinates, gains, actions, and observations differed; thus, they do not establish intrinsic superiority over PACE or actuator networks. For the actuator-network configuration, the policy achieved continuous hopping in simulation but failed to take off on hardware. The substantially lower hardware currents cannot be attributed uniquely to the actuator-network model because the evaluated configuration also used joint-space feedback with substantially lower PD gains. A further possible source of discrepancy is the actuator-network training target. Because the target joint torque was estimated from spring deflection, it may contain components induced by joint-side loading in addition to actuator-generated torque. When learned as a mapping from joint-position error and velocity to joint torque, such load-dependent components may be reproduced as active actuation in simulation, potentially overestimating the available actuator torque. These effects were not isolated from the other configuration differences.

The present study is limited to a vertically constrained 3-DoF single-legged robot, a single platform with one SEA-stiffness configuration, a single step-command amplitude with one response per loading condition for each SEA in the applicability assessment, and a single training run per policy-training configuration; variability across independent policy-training runs was not evaluated.

\section{CONCLUSIONS}

This paper addressed the Real2Sim modeling problem for high-reduction-ratio, low-stiffness SEAs, where large spring deformation leads to substantial discrepancies between actuator- and joint-side motions. We proposed DAS-Sim2Real, a Sim2Real framework that integrates high-gain actuator-space control, decoupled actuator--spring modeling, and corresponding policy action and observation design.


The applicability assessment showed only small differences in the closed-loop actuator responses across distinct joint-side loading conditions, and the actuator model identified from the hip SEA was reused unchanged across all three identical SEA units. A policy trained entirely in simulation maintained continuous hopping throughout all three 5-s hardware trials without real-world fine-tuning or actuator-specific re-identification, whereas the ideal-actuator policy failed to maintain continuous hopping in any hardware trial. These results support explicitly representing both closed-loop actuator dynamics and spring elasticity as a practical Sim2Real approach for the tested low-stiffness SEA platform.










\bibliographystyle{IEEEtran}
\bibliography{references}

@article{wensing2017proprioceptive,
  title={Proprioceptive actuator design in the {MIT Cheetah}: Impact mitigation and high-bandwidth physical interaction for dynamic legged robots},
  author={Wensing, Patrick M and Wang, Albert and Seok, Sangok and Otten, David and Lang, Jeffrey and Kim, Sangbae},
  journal={IEEE Transactions on Robotics},
  volume={33},
  number={3},
  pages={509--522},
  year={2017},
  publisher={IEEE}
}

@inproceedings{katz2019mini,
  title={{Mini Cheetah}: A platform for pushing the limits of dynamic quadruped control},
  author={Katz, Benjamin and Di Carlo, Jared and Kim, Sangbae},
  booktitle={2019 International Conference on Robotics and Automation (ICRA)},
  pages={6295--6301},
  year={2019},
  organization={IEEE}
}

@inproceedings{xie2021dynamics,
  title={Dynamics randomization revisited: A case study for quadrupedal locomotion},
  author={Xie, Zhaoming and Da, Xingye and Van de Panne, Michiel and Babich, Buck and Garg, Animesh},
  booktitle={2021 IEEE International Conference on Robotics and Automation (ICRA)},
  pages={4955--4961},
  year={2021},
  organization={IEEE}
}

@article{margolis2024rapid,
  title={Rapid locomotion via reinforcement learning},
  author={Margolis, Gabriel B and Yang, Ge and Paigwar, Kartik and Chen, Tao and Agrawal, Pulkit},
  journal={The International Journal of Robotics Research},
  volume={43},
  number={4},
  pages={572--587},
  year={2024},
  publisher={SAGE Publications Sage UK: London, England}
}

@inproceedings{pratt1995series,
  title={Series elastic actuators},
  author={Pratt, Gill A and Williamson, Matthew M},
  booktitle={Proceedings 1995 IEEE/RSJ International Conference on Intelligent Robots and Systems (IROS). Human robot interaction and cooperative robots},
  volume={1},
  pages={399--406},
  year={1995},
  organization={IEEE}
}

@article{radford2015valkyrie,
  title={Valkyrie: {NASA}'s first bipedal humanoid robot},
  author={Radford, Nicolaus A and Strawser, Philip and Hambuchen, Kimberly and Mehling, Joshua S and Verdeyen, William K and Donnan, A Stuart and Holley, James and Sanchez, Jairo and Nguyen, Vienny and Bridgwater, Lyndon and others},
  journal={Journal of Field Robotics},
  volume={32},
  number={3},
  pages={397--419},
  year={2015},
  publisher={Wiley Online Library}
}

@inproceedings{hutter2016anymal,
  title={{ANYmal-A} highly mobile and dynamic quadrupedal robot},
  author={Hutter, Marco and Gehring, Christian and Jud, Dominic and Lauber, Andreas and Bellicoso, C Dario and Tsounis, Vassilios and Hwangbo, Jemin and Bodie, Karen and Fankhauser, Peter and Bloesch, Michael and others},
  booktitle={2016 IEEE/RSJ International Conference on Intelligent Robots and Systems (IROS)},
  pages={38--44},
  year={2016},
  organization={IEEE}
}

@inproceedings{park2016dynamic,
  title={Dynamic analysis of reaction force sensing series elastic actuator as unlumped two mass system},
  author={Park, Yongsu and Oh, Sehoon and Zoe, Heeseung},
  booktitle={IECON 2016-42nd Annual Conference of the IEEE Industrial Electronics Society},
  pages={5784--5789},
  year={2016},
  organization={IEEE}
}

@mastersthesis{jiang2018unified,
  author = {Yifan Jiang},
  title  = {Development of a Model-based Unified Torque Controller
            for {PMSM}-based Series Elastic Actuators},
  school = {ETH Zurich},
  type   = {Semester Thesis},
  year   = {2018}
}

@article{martignetti2024act,
  title={{EM-Act}: A modular series elastic actuator for dynamic robots},
  author={Gopanunni, Ramesh Krishnan Muttathil and Martignetti, Lorenzo and Iotti, Francesco and Ranjan, Alok and Angelini, Franco and Garabini, Manolo},
  journal={IEEE Open Journal of the Industrial Electronics Society},
  volume={5},
  pages={468--480},
  year={2024},
  publisher={IEEE}
}

@inproceedings{koda2024development,
  title={Development of Bidirectional Series Elastic Actuator with Torsion Coil Spring and Implementation to the Legged Robot},
  author={Koda, Yuta and Osawa, Hiroshi and Nagatsuka, Norio and Kariya, Shinichi and Inagawa, Taeko and Ishizuka, Kensaku},
  booktitle={2024 IEEE/RSJ International Conference on Intelligent Robots and Systems (IROS)},
  pages={9082--9087},
  year={2024},
  organization={IEEE}
}

@article{yamamori2026actuator,
  title={Actuator Reality Shaping for Zero-Shot Sim-to-Real Robot Learning},
  author={Yamamori, Satoshi and Ishihara, Koji and Minamikawa, Kenjiro and Ohmori, Ryosei and Yasaki, Taiyo and Sugimoto, Norikazu and Morimoto, Jun},
  journal={arXiv preprint arXiv:2607.02205},
  year={2026}
}

@article{gehring2016practice,
  title={Practice makes perfect: An optimization-based approach to controlling agile motions for a quadruped robot},
  author={Gehring, Christian and Coros, Stelian and Hutter, Marco and Bellicoso, Carmine Dario and Heijnen, Huub and Diethelm, Remo and Bloesch, Michael and Fankhauser, P{\'e}ter and Hwangbo, Jemin and Hoepflinger, Mark and others},
  journal={IEEE Robotics \& Automation Magazine},
  volume={23},
  number={1},
  pages={34--43},
  year={2016},
  publisher={IEEE}
}

@article{hwangbo2019learning,
  title={Learning agile and dynamic motor skills for legged robots},
  author={Hwangbo, Jemin and Lee, Joonho and Dosovitskiy, Alexey and Bellicoso, Dario and Tsounis, Vassilios and Koltun, Vladlen and Hutter, Marco},
  journal={Science Robotics},
  volume={4},
  number={26},
  pages={eaau5872},
  year={2019},
  publisher={American Association for the Advancement of Science}
}

@inproceedings{rudin2022learning,
  title={Learning to walk in minutes using massively parallel deep reinforcement learning},
  author={Rudin, Nikita and Hoeller, David and Reist, Philipp and Hutter, Marco},
  booktitle={Conference on Robot Learning},
  pages={91--100},
  year={2022},
  organization={PMLR}
}

@article{raffin2024open,
    title={An Open-Loop Baseline for Reinforcement Learning Locomotion Tasks},
    author={Raffin, Antonin and Sigaud, Olivier and Kober, Jens and Albu-Sch{\"a}ffer, Alin and Silv{\'{e}}rio, Jo{\~{a}}o and Stulp, Freek},
    journal={Reinforcement Learning Journal},
    volume={1},
    issue={1},
    year={2024}
}

@article{bjelonic2026towards,
  author  = {Bjelonic, Filip and Tischhauser, Fabian and Hutter, Marco},
  title   = {Towards Bridging the Gap: Systematic Sim-to-Real Transfer for Diverse Legged Robots},
  journal = {The International Journal of Robotics Research},
  year    = {2026},
  month   = jul,
  doi     = {10.1177/02783649261459628},
  note    = {{OnlineFirst}}
}

@article{scaldaferri2025otto,
  title={{Otto—Design and control of an 8-DoF SEA-driven quadrupedal robot}},
  author={Scaldaferri, Antonello and Tolomei, Simone and Iotti, Francesco and Gambino, Paolo and Pierallini, Michele and Angelini, Franco and Garabini, Manolo},
  journal={IEEE Open Journal of the Industrial Electronics Society},
  volume={6},
  pages={820--839},
  year={2025},
  publisher={IEEE}
}

@inproceedings{sambhus2023real,
  title={Real-time model-free deep reinforcement learning for force control of a series elastic actuator},
  author={Sambhus, Ruturaj and Gokce, Aydin and Welch, Stephen and Herron, Connor W and Leonessa, Alexander},
  booktitle={2023 IEEE/RSJ International Conference on Intelligent Robots and Systems (IROS)},
  pages={5645--5652},
  year={2023},
  organization={IEEE}
}

@article{raffin2022learning,
  title={Learning to exploit elastic actuators for quadruped locomotion},
  author={Raffin, Antonin and Seidel, Daniel and Kober, Jens and Albu-Sch{\"a}ffer, Alin and Silv{\'e}rio, Jo{\~a}o and Stulp, Freek},
  journal={arXiv preprint arXiv:2209.07171},
  year={2022}
}

@article{singh2023learning,
  title={Learning bipedal walking for humanoids with current feedback},
  author = {Singh, Rohan P. and Xie, Zhaoming and Gergondet, Pierre and Kanehiro, Fumio},
  journal={IEEE Access},
  volume={11},
  pages={82013--82023},
  year={2023},
  publisher={IEEE}
}

@inproceedings{katayama2025learning,
  title={Learning Bipedal Locomotion on Gear-Driven Humanoid Robot Using Foot-Mounted {IMUs}},
  author={Katayama, Sotaro and Koda, Yuta and Nagatsuka, Norio and Kinoshita, Masaya},
  booktitle={2025 IEEE-RAS 24th International Conference on Humanoid Robots (Humanoids)},
  pages={1101--1108},
  year={2025},
  organization={IEEE}
}

@article{schulman2017proximal,
  title={Proximal policy optimization algorithms},
  author={Schulman, John and Wolski, Filip and Dhariwal, Prafulla and Radford, Alec and Klimov, Oleg},
  journal={arXiv preprint arXiv:1707.06347},
  year={2017}
}

@article{mittal2025isaac,
  title={{Isaac Lab}: A {GPU}-accelerated simulation framework for multi-modal robot learning},
  author={Mittal, Mayank and Roth, Pascal and Tigue, James and Richard, Antoine and Zhang, Octi and Du, Peter and Serrano-Munoz, Antonio and Yao, Xinjie and Zurbr{\"u}gg, Ren{\'e} and Rudin, Nikita and others},
  journal={arXiv preprint arXiv:2511.04831},
  year={2025}
}

@INPROCEEDINGS{Pinto-RSS-18, 
    AUTHOR    = {Lerrel Pinto AND Marcin Andrychowicz AND Peter Welinder AND Wojciech Zaremba AND Pieter Abbeel}, 
    TITLE     = {Asymmetric Actor Critic for Image-Based Robot Learning}, 
    BOOKTITLE = {Proceedings of Robotics: Science and Systems}, 
    YEAR      = {2018}, 
    ADDRESS   = {Pittsburgh, Pennsylvania}, 
    MONTH     = {June}, 
    DOI       = {10.15607/RSS.2018.XIV.008} 
}

\end{document}